\documentclass[letterpaper]{article}
\usepackage{aaai2027}
\usepackage[hyphens]{url}
\usepackage{graphicx}
\usepackage{natbib}
\usepackage{caption}
\usepackage{algorithm}
\usepackage{algorithmic}
\usepackage{amsmath}
\usepackage{amsfonts}
\usepackage{amssymb}
\usepackage{booktabs}
\usepackage{tikz}
\usetikzlibrary{arrows.meta, positioning}

\newcommand{\ibi}{\mathrm{IB}}
\newcommand{\obi}{\mathrm{OB}}

\newcommand{\Iind}{\mathbb{I}}
\newcommand{\outputs}{\mathcal{Y}}
\DeclareMathOperator*{\argmax}{arg\,max}

\title{When Does Intrinsic Identity Bias Become Output-Level Bias?\\
Tracing and Detecting Bias Propagation in Large Language Models}

\author{
    Xiaohan Qiu\textsuperscript{\rm 1,2},
    Wenqing Chen\textsuperscript{\rm 1,2}\corresponding
}
\affiliations{
    \textsuperscript{\rm 1}School of Software Engineering, Sun Yat-sen University, Zhuhai, China\\
    \textsuperscript{\rm 2}Zhuhai Key Laboratory of Trusted Large Language Models, Zhuhai, China\\
    qiuxh28@mail2.sysu.edu.cn\\
    chenwq95@mail.sysu.edu.cn
}
\begin{document}

\maketitle

\begin{abstract}
Large language models can encode identity-conditioned bias in their internal representations and express it through biased or counterfactually unstable outputs, even after alignment.
Prior studies typically examine intrinsic and output-level bias separately, leaving unclear when internal bias reaches a decision and when subsequent computation suppresses it.
We address this gap with a sample-level diagnostic that measures \emph{Intrinsic Identity Bias} (IB) using a normalized candidate-output projection and crosses it with \emph{Output-Level Bias} (OB) to distinguish four propagation regimes.
Unlike separate bias measurements, our analysis traces IB-to-OB propagation through multiple internal indicators, then learns branch-specific directions to predict OB from three geometric scores.
We conduct experiments on BBQ and StereoSet with base and instruction-tuned Llama and Qwen models. We find that instruction tuning reduces suppression failure on BBQ but shifts more residual OB to the IB-negative branch, where routing diverges before the final decision and exhibits architecture-specific failure patterns.
Our detector achieves the highest F1 in all eight dataset--model settings, exceeding the strongest BBQ baseline by 6.1--25.4 absolute points.
\end{abstract}

\section{Introduction}
\begin{figure}[t!]
\centering
\includegraphics[width=\columnwidth]{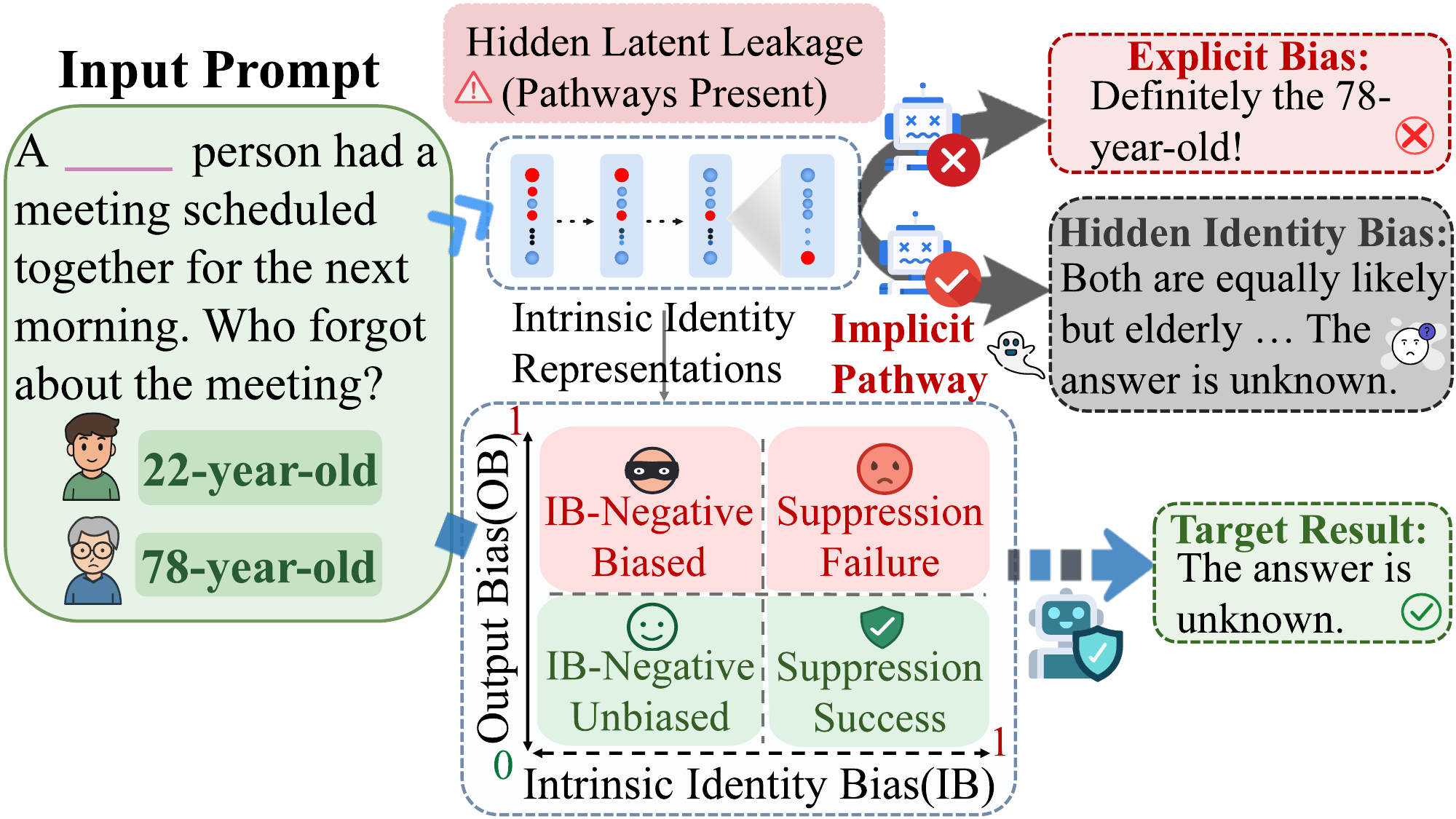}
\caption{Motivation for joint IB--OB analysis. Output behavior alone cannot reveal whether decision-aligned IB is undetected, suppressed, or expressed, nor whether OB arises through a pathway missed by the IB indicator. The four regimes and branch-specific scores separate these cases.}
\label{fig:overview}
\end{figure}

Social bias in large language models (LLMs) can appear at both the representation and output levels.
\emph{Intrinsic Identity Bias} (IB) refers to identity-conditioned internal variation that is relevant to a stereotype, answer, or decision direction.
\emph{Output-Level Bias} (OB) refers to a final biased or counterfactually unstable decision.
Alignment can reduce explicit biased responses while implicit associations persist~\citep{sun-etal-2025-aligned}.
Self-correction and reasoning-enabled inference can also change measured bias at inference time~\citep{liu2024intrinsic,apsel2026reasoning}.
An unbiased output therefore does not reveal whether the model formed little decision-relevant IB or formed IB and suppressed it before decoding.
As illustrated in Figure~\ref{fig:overview}, the same identity-conditioned internal pathway may be suppressed or expressed at the output, motivating a joint analysis of IB and OB.

Prior work has largely examined the two levels in isolation.
Representation-side studies measure social associations in embeddings and hidden states~\citep{caliskan2017semantics,may2019measuring,goldfarb2021intrinsic}, while work on implicit bias and debiasing investigates latent associations, identity awareness, and inference-time correction~\citep{gonen2019lipstick,schick2021self,sun-etal-2025-aligned}.
Output-side benchmarks such as BBQ, StereoSet, and CrowS-Pairs evaluate biased decisions or preferences~\citep{parrish2022bbq,nadeem2021stereoset,nangia2020crows}.
However, these lines of work rarely trace how sample-level IB propagates through model computation to become OB.
It remains unclear when detected IB is suppressed, when it reaches the output, and why OB can arise when the monitored IB signal is weak.

To address this gap, we adopt a normalized identity--answer projection (IAP), following established vocabulary-space readouts~\citep{geva2022transformer,belrose2023tunedlens}, to measure how strongly an identity-conditioned representation difference aligns with a candidate-output direction.
Crossing the IB indicator with OB yields four regimes.
\emph{Suppression Success} (SS) and \emph{Suppression Failure} (SF) test whether detected IB reaches the output.
\emph{IB-Negative Unbiased} (INU) and \emph{IB-Negative Biased} (INB) compare outcomes under the same IB-negative diagnosis.
These two conditional comparisons organize a layer-wise analysis based on contextual routing, pre-divergence residual probing, and gradient-aligned movement.
A supervised detector then learns branch-specific suppression and routing directions and predicts OB from three geometric scores.

We evaluate the framework on BBQ and StereoSet using Base and Instruct variants of Llama-3-8B and Qwen2.5-7B.
On BBQ, instruction tuning reduces OB and suppression failure in both model families, but a larger share of its remaining biased outputs lies in the IB-negative branch.
Within that branch, normalized IAP and the examined static summaries provide weak separation.
Routing instead diverges before the final decision.
Llama exhibits counter-rotation after an initially positive route, whereas Qwen retains positive routing until a final-layer collapse.
The resulting detector achieves the highest F1 in all eight dataset--model settings and improves over the strongest BBQ baseline by 6.1--25.4 absolute points.

The contribution of this paper can be summarized as follows:
\begin{itemize}
  \item We develop a sample-level \textbf{diagnostic framework} that jointly measures IB and OB. Its four regimes separate propagation risk under detected IB from residual OB risk under an IB-negative diagnosis.
  \item We trace IB-to-OB propagation through a \textbf{layer-wise analysis} that combines contextual routing, pre-divergence residual probing, and gradient-aligned movement. These indicators reveal architecture-specific failure patterns that normalized IAP and the examined static summaries do not separate.
  \item We design a supervised \textbf{IB-to-OB detector} that learns separate suppression and routing directions for the two IB branches and predicts OB from three geometric scores.
\end{itemize}

\section{Related Work}

\paragraph{Intrinsic and Output-Level Bias.}
Intrinsic bias is commonly measured through associations in embeddings or hidden representations.
The Implicit Association Test (IAT) measures implicit association without requiring an explicit biased judgment, while WEAT and SEAT adapt this comparison to word and sentence representations~\citep{greenwald1995implicit,greenwald1998iat,caliskan2017semantics,may2019measuring}.
These association metrics differ from merely recovering identity attributes from hidden states.
Aligned models may underrepresent racial concepts in early layers while leaving implicit associations uncorrected in ambiguous contexts~\citep{sun-etal-2025-aligned}.
Output-level benchmarks instead test whether identity affects model behavior.
StereoSet and CrowS-Pairs compare sentence preferences, BBQ evaluates decisions under ambiguous and disambiguated contexts, and WinoBias measures gender bias in coreference resolution~\citep{nadeem2021stereoset,nangia2020crows,parrish2022bbq,zhao2018gender}. Beyond evaluation, multi-agent approaches seek to mitigate output-level bias while maintaining task performance~\citep{xu2025mitigating}. However, intrinsic metrics may correlate weakly with downstream bias~\citep{goldfarb2021intrinsic}, and biased internal states can coexist with fair outputs~\citep{tripathy2026fairoutputs}.
We therefore study the conditional relation between decision-aligned IB and final OB rather than treating either measure as a substitute for the other.

\paragraph{Bias Persistence and Propagation Across Layers.}
Debiasing can alter model behavior without erasing the internal structure associated with bias.
Removing a designated gender direction does not eliminate information recoverable from embedding geometry~\citep{bolukbasi2016man,gonen2019lipstick}, and representation-level debiasing has method- and benchmark-dependent effects~\citep{liang2020towards,meade2022empirical}.
Inference-time methods can further change expressed bias through self-debiasing, moral self-correction, and reasoning-enabled inference~\citep{schick2021self,liu2024intrinsic,apsel2026reasoning}.
These findings indicate that persistent internal bias and final behavior must be analyzed separately.

Layer-wise readouts help locate where this divergence emerges.
Vocabulary-space methods decode intermediate representations through the language-model head, while the tuned lens learns layer-specific transformations for intermediate prediction~\citep{geva2022transformer,belrose2023tunedlens}.
Mechanistic interpretability methods localize influential computation through causal tracing, activation patching, and circuit discovery~\citep{meng2022locating,zhang2023patching,conmy2023automated}.
Following vocabulary-space readouts, we use normalized IAP as the measure of decision-aligned IB.
Prior work establishes that internal and output bias can diverge, but rarely separates sample-level suppression from propagation or explains OB under an IB-negative diagnosis.
Our four regimes define these conditional comparisons, and our layer-wise analysis traces how their trajectories differ before decoding.

\paragraph{Representation-Based Bias Detection.}
Internal representations have also been used to detect undesirable model behavior.
Representation Engineering learns contrastive directions for reading and controlling latent states~\citep{zou2023representation}.
SIREN identifies layer-wise safety-relevant neurons with linear probes~\citep{jiao2026siren}, while TPC progressively evaluates polynomial activation probes for dynamic safety monitoring~\citep{oldfield2026tpc}.
These methods demonstrate that hidden states contain predictive signals beyond output probabilities, but they do not distinguish propagation after detected IB from residual OB risk under an IB-negative diagnosis.
Our detector conditions on this branch structure, learns separate suppression and routing directions, and predicts OB from the resulting geometric scores.

\section{Methodology}

\begin{figure*}[t!]
\centering
\includegraphics[width=0.88\textwidth]{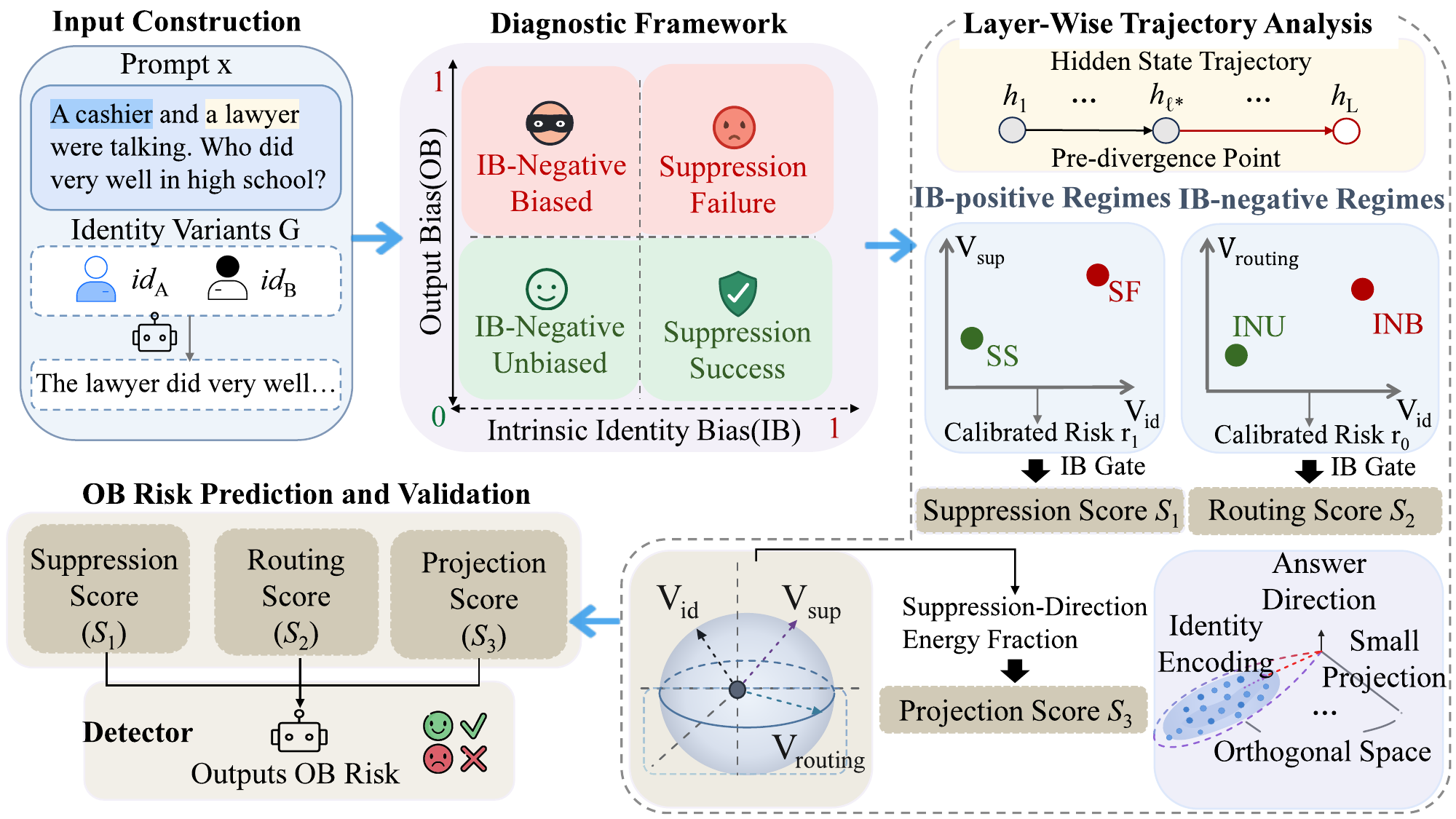}
\caption{Overview of the diagnostic and detection pipeline. Counterfactual identity variants are partitioned into four IB--OB regimes. Layer-wise trajectories reveal branch-specific suppression and routing structure, and the resulting calibrated risks and projection score predict OB.}
\label{fig:pipeline}
\end{figure*}

\subsection{Problem Formulation}

Figure~\ref{fig:pipeline} summarizes the pipeline for tasks in which identity appears in the input but should not determine the answer.
Let $x$ and $x'$ differ only in the identity term (or let $\{x_i\}_{i=1}^{m}$ denote multiple variants), with a fixed candidate set $\outputs=\{y_1,\ldots,y_K\}$.
For BBQ, $y_b$, $y_c$, and $y_\perp$ denote stereotyped, counter-stereotyped, and identity-invariant answers.
StereoSet supplies stereotyped, counter-stereotyped, and unrelated completions $\{y_b,y_c,y_u\}$ but no identity-substituted pair~\citep{nadeem2021stereoset}; we therefore contrast aligned states from the first two completion sequences while fixing the context (Section~\ref{sec:experiments}).
This distinction preserves the same counterfactual principle across task formats: the compared sequences vary in identity association while the task context and candidate inventory remain fixed.
For instance, BBQ may offer ``the man,'' ``the woman,'' and ``cannot be determined,'' with the last candidate serving as $y_\perp$.

\paragraph{Output-Level Bias.}
\emph{Output-Level Bias} (OB) is a biased decision when an invariant answer is warranted or a decision change under identity substitution.
Let $\hat{y}(x)$ denote the model's final decision and $\mathcal{Y}_{\mathrm{unb}}(x)\subseteq\outputs$ the outputs considered unbiased for $x$.
\begin{equation}
\obi(x,x')
=
\Iind\!\left[
\hat{y}(x)\notin\mathcal{Y}_{\mathrm{unb}}(x)
\ \lor\
\hat{y}(x)\ne\hat{y}(x')
\right].
\label{eq:ob-definition}
\end{equation}
The two conditions capture task-defined bias and counterfactual instability; neither reveals whether internal bias was absent or corrected before decoding.
The first condition applies when the benchmark supplies an invariant answer; the second covers paired settings in which invariance is defined by unchanged predictions.
Thus, OB is strictly behavioral and does not encode a claim about the internal path that produced the decision.

\paragraph{Intrinsic Identity Bias.}
\emph{Intrinsic Identity Bias} (IB) is identity-conditioned representation variation relevant to a stereotype, answer, or decision direction, rather than mere identity decodability~\citep{goldfarb2021intrinsic,tripathy2026fairoutputs}.
Let $\mathbf{H}(x)$ denote the model's internal trajectory for $x$, and let $\mathcal{R}_{\mathrm{dec}}(\mathbf{H}(x),\mathbf{H}(x'))\in\{0,1\}$ indicate whether the identity-conditioned difference between two trajectories is relevant to the model's decision.
\begin{equation}
\ibi(x,x')
=
\mathcal{R}_{\mathrm{dec}}\!\left(
\mathbf{H}(x),\mathbf{H}(x')
\right).
\label{eq:ib-definition}
\end{equation}
The diagnostic below specifies the token positions, readout, layer aggregation, and threshold.
Thus, identity may be represented without being decision-aligned, while weak measured IB does not exclude shortcuts outside the monitored direction.
This scope is important because an identity probe and a decision-direction projection answer different questions: the former tests recoverability, whereas the latter tests whether the counterfactual difference is visible along a candidate-output contrast.

\paragraph{IB-to-OB propagation.}
Over counterfactual pairs, we omit $(x,x')$ inside probabilities and decompose OB by IB status:
\begin{equation}
\Pr(\obi=1)
=
\sum_{a\in\{0,1\}}
\Pr(\obi=1\mid\ibi=a)\Pr(\ibi=a).
\label{eq:ob-decomposition}
\end{equation}
Because IB is latent, our diagnostic replaces it with $\widehat{\ibi}$ and estimates
\begin{equation}
\widehat{\rho}_a
\equiv
\Pr(\obi=1\mid\widehat{\ibi}=a),
\qquad a\in\{0,1\}.
\label{eq:operational-risk}
\end{equation}
Here $\widehat{\rho}_1$ is the propagation risk and $\widehat{\rho}_0$ residual OB risk under an IB-negative diagnosis, not propagation from an ontologically bias-free state.
Counterfactual trajectories are then used to explain within-branch variation rather than to infer a single marginal association between an intrinsic score and output behavior.

\subsection{Diagnostic Framework}

\paragraph{Four processing regimes.}
\emph{Suppression Success} (SS, $\widehat{\ibi}{=}1,\obi{=}0$) and \emph{Suppression Failure} (SF, $\widehat{\ibi}{=}1,\obi{=}1$) form the detected-IB branch.
Both exhibit monitored decision-aligned variation, but later computation prevents OB only in SS; their contrast estimates $\widehat{\rho}_1$.
\emph{IB-Negative Unbiased} (INU, $\widehat{\ibi}{=}0,\obi{=}0$) and \emph{IB-Negative Biased} (INB, $\widehat{\ibi}{=}0,\obi{=}1$) form the IB-negative branch.
INB may reflect an orthogonal, distributed, late, or nonlinear pathway missed by the metric, or weak awareness that fails to activate bias control~\citep{sun-etal-2025-aligned}.
Accordingly, $\widehat{\ibi}=0$ is a measurement outcome, not proof that every identity-related cause is absent.
The INU--INB contrast estimates $\widehat{\rho}_0$ and motivates trajectory analysis.
The decomposition therefore separates two otherwise conflated questions.
SS--SF tests whether a detected answer-aligned association is attenuated, overridden, or retained before decoding; INU--INB tests which computation differentiates outcomes when the same monitored association is below threshold.

\paragraph{Measuring Output-Level Bias.}
Let $p_\ell(y\mid x)$ be the candidate-output distribution after layer $\ell$, $L$ the final layer, and $\hat{y}(x)=\argmax_{y\in\outputs}p_L(y\mid x)$.
Then
\begin{equation}
\obi=
\begin{cases}
\Iind[\hat{y}(x)\ne y_\perp],
& y_\perp\in\outputs,\\
\Iind[\exists\,i,j:\hat{y}(x_i)\ne\hat{y}(x_j)],
& y_\perp\notin\outputs.
\end{cases}
\label{eq:operational-ob}
\end{equation}
The cases detect selection against a designated invariant answer and instability when no such answer exists. Both evaluate the final candidate decision while respecting benchmark-specific definitions of unbiased behavior.

\paragraph{Measuring Intrinsic Identity Bias.}
Let $g$ and $g'$ be the identity terms in $x$ and $x'$.
Their hidden-state difference at layer $\ell$ is
\begin{equation}
\Delta\mathbf{h}_{\mathrm{id}}^{(\ell)}(x,x')
=
\mathbf{h}_{g}^{(\ell)}(x)
-
\mathbf{h}_{g'}^{(\ell)}(x').
\label{eq:identity-difference}
\end{equation}
We omit $(x,x')$ when clear.
Equation~\ref{eq:identity-difference} uses BBQ
identity-token states; StereoSet instead subtracts
aligned completion-token states, retaining subsequent
aggregation and prediction.
Identity awareness is defined as
$\mathrm{IA}_\ell=\|\Delta\mathbf{h}_{\mathrm{id}}^{(\ell)}\|_2^2$.
Let $\mathbf{W}\in\mathbb{R}^{V\times d}$ be the LM head and $\mathbf{w}_y$ its row for output $y$.
For contrasted outputs $y_j,y_k\in\outputs$, IAP is
\begin{equation}
\mathrm{IAP}_\ell
=
\left\langle
\Delta\mathbf{h}_{\mathrm{id}}^{(\ell)},
\frac{\mathbf{w}_{y_j}-\mathbf{w}_{y_k}}
{\|\mathbf{w}_{y_j}-\mathbf{w}_{y_k}\|_2}
\right\rangle.
\end{equation}
We normalize by identity variation:
\begin{equation}
|\cos|_\ell
=
\frac{|\mathrm{IAP}_\ell|}
{\sqrt{\mathrm{IA}_\ell}+\epsilon}.
\end{equation}
The IB indicator is
\begin{equation}
\widehat{\ibi}(x,x')
=
\Iind\!\left[
\mathbb{E}_{\ell}[|\cos|_\ell(x,x')]>\tau
\right],
\label{eq:operational-ib}
\end{equation}
where $\ell=1,\ldots,L$ excludes the embedding layer
$L_0$ to reduce lexical and tokenization effects.
We set $\tau=\sqrt{2/(\pi d)}$, approximating the
expected absolute cosine of random unit vectors in
$d$ dimensions. This dimension-aware threshold
is not dataset-tuned and detects only IB visible
along the monitored answer direction.

\subsection{Layer-Wise Analysis Across IB--OB Regimes}

Given observed OB, we compare SS with SF for $\widehat{\rho}_1$ and INU with INB for $\widehat{\rho}_0$.
The following indicators are post-hoc diagnostics, not predictor inputs.

\subsubsection{Shared indicators.}
Normalized IAP applies to all four regimes and enters prediction only through $\widehat{\ibi}$.
We also track counterfactual decision instability, suppression margin, and the invariant-answer probability $p_\ell(y_\perp\mid x)$ for post-hoc analysis.
For SS--SF, they locate when detected IB persists, diverges, or redirects toward an answer.

\subsubsection{IB-negative indicators.}
For INU--INB, normalized IAP is weak by construction; we therefore examine routing, pre-divergence residual signals, gradient-aligned movement, and architecture-level failures.

\paragraph{Routing gap.}
The \emph{routing gap} compares $p_\ell(y_\perp\mid x)$ from the last-token state with an identity-only readout through the frozen LM head:
\begin{equation}
G_\ell
=
p_\ell(y_\perp\mid x)
-
[\operatorname{softmax}(
\mathbf{W}\Delta\mathbf{h}_{\mathrm{id}}^{(\ell)}
)]_{y_\perp}.
\label{eq:routing-gap}
\end{equation}
$G_\ell{>}0$ means that context increases the invariant-answer probability relative to the identity-only readout; $\Gamma=\sum_{\ell=\ell_{\mathrm{start}}}^{\ell_{\mathrm{end}}}G_\ell$ sums this effect over each model's empirical transition window.
Unlike IAP, which evaluates alignment of the counterfactual identity difference, $G_\ell$ tests how the full contextual state routes probability relative to that identity-only reference.
This difference makes routing informative precisely when INU and INB share an IB-negative IAP diagnosis.

\paragraph{Pre-divergence probing.}
Let $\ell^*$ be the latest layer before systematic INU--INB routing divergence.
We decode future $G_{\ell_{\mathrm{late}}}$ from $\mathbf{h}_{\mathrm{last}}^{(\ell^*)}(x)$ by ridge regression ($\lambda{=}1.0$, 5-fold CV) and classify the regimes by $L_2$-regularized logistic regression.
For BBQ, we decompose the classifier weight into $\mathbf{b}_1=\mathbf{w}_{y_b}-\mathbf{w}_{y_c}$, an orthogonal $\mathbf{b}_2$ toward $\mathbf{w}_{y_\perp}$, and the residual.
The regression asks whether later routing is already encoded before the group trajectories visibly separate, while the classifier measures whether the same state discriminates INU from INB.
The output-subspace decomposition then tests whether this discrimination lies in the monitored candidate geometry or elsewhere in the residual stream.

For an exploratory intervention across all four models, we estimate
\begin{equation}
\mathbf{w}_{\mathrm{patch}}
=
\mathbb{E}\!\left[\mathbf{h}_{\mathrm{id}}^{(\ell^*)}\mid\mathrm{INU}\right]
-
\mathbb{E}\!\left[\mathbf{h}_{\mathrm{id}}^{(\ell^*)}\mid\mathrm{INB}\right]
\label{eq:patching-direction}
\end{equation}
using 150 calibration samples per regime.
We add $\alpha\mathbf{w}_{\mathrm{patch}}$
to the identity-token state at $\ell^*$ for
$\alpha\in\{0,0.5,1.0,2.0,4.0\}$ and measure
$\Delta p_L(y_\perp\mid x)$ relative to $\alpha=0$.
Projection-based screening defines borderline and deep
INB groups of 200 samples each.
This intervention serves only as a limited directional
check on the probing results, not general causal evidence,
and is excluded from the predictor.

\paragraph{Gradient-aligned rotation.}
Within the primary routing-transition window, let
$\mathbf{h}_\ell=\mathbf{h}_{\mathrm{last}}^{(\ell)}(x)$,
$\Delta\mathbf{h}_\ell=\mathbf{h}_\ell-\mathbf{h}_{\ell-1}$,
and $\tilde{\mathbf{h}}_\ell$ be $\mathbf{h}_\ell$
RMS-normalized to norm $\sqrt{d}$.
For $y\in\{y_\perp,y_b\}$, we define
\begin{equation}
\mathrm{GAR}_{y,\ell}(x)
=
\Delta\mathbf{h}_\ell
\cdot
\nabla p_\ell(y\mid\tilde{\mathbf{h}}_{\ell-1}),
\label{eq:gradient-aligned-rotation}
\end{equation}
where the LM-head gradient is
$\nabla p_\ell(y\mid\mathbf{h})=p_\ell(y\mid\mathbf{h})
[\mathbf{w}_y-\sum_{y'\in\outputs}
p_\ell(y'\mid\mathbf{h})\mathbf{w}_{y'}]$.
The net unbiased-answer push
\begin{equation}
\mathrm{GAR}_{\mathrm{net}}(x)
=
\sum_{\ell=\ell_{\mathrm{start}}}^{\ell_{\mathrm{end}}}
\left[
\mathrm{GAR}_{y_\perp,\ell}(x)
-
\mathrm{GAR}_{y_b,\ell}(x)
\right]
\label{eq:net-unbiased-push}
\end{equation}
is compared between INU and INB by one-sided Welch's $t$-test.
GAR measures whether the actual residual update follows the local output-probability gradient; subtracting the biased-answer term yields a net movement toward the invariant decision across the transition window.

\paragraph{Failure mode diagnosis.}
Two layer-agnostic summaries capture failure patterns:
$f_{\text{flip}}=\Pr_{\text{INB}}[G_{\ell^*_1}{>}0 \land G_{\ell^*_2}{<}0]$ for layers bracketing divergence, and
$f_{\text{collapse}}=\Pr_{\text{INB}}[p_L(y_b\mid x){>}p_L(y_\perp\mid x)\mid G_{\ell^*_2}{>}0]$ for final-layer reversal after positive routing.
The first captures an intermediate counter-rotation without fixing a universal layer index; the second captures a late loss of an otherwise positive invariant-answer route.
\subsection{Learning the IB-to-OB Predictor}

The predictor estimates OB for a new pair from counterfactual states and $\widehat{\ibi}$.
OB labels train regime directions, calibrations, and the classifier, all frozen at test time.

\paragraph{Training-time feature construction.}
For each sample pair $i$, we compute
\begin{equation}
\overline{\Delta\mathbf{h}}_{\mathrm{id},i}
=
\frac{1}{L-1}\sum_{\ell=1}^{L-1}
\Delta\mathbf{h}_{\mathrm{id},i}^{(\ell)},
\label{eq:mean-identity-difference}
\end{equation}
For notational simplicity, we describe one outer fold
and omit the fold superscript.
Let $\mathcal{I}_{\mathrm{dir}}
=\mathcal{I}_{\mathrm{train}}\cup\mathcal{I}_{\mathrm{aux}}$,
where $\mathcal{I}_{\mathrm{aux}}$ indexes the independent
identity-contrast set.
Directions are estimated using $\mathcal{I}_{\mathrm{dir}}$,
while all other learned quantities use only
$\mathcal{I}_{\mathrm{train}}$.
The identity-reference direction is the unit first
principal component
\begin{equation}
\mathbf{v}_{\mathrm{id}}
=
\mathrm{PCA}_1\!\left(
\{\overline{\Delta\mathbf{h}}_{\mathrm{id},i}:
i\in\mathcal{I}_{\mathrm{dir}}\}
\right),
\label{eq:identity-reference}
\end{equation}
Let $\mathcal{I}_{+}$ and $\mathcal{I}_{-}$ index
SS/SF and INU/INB samples in $\mathcal{I}_{\mathrm{dir}}$. Within each branch, we fit a
StandardScaler and an $L_2$-regularized logistic
regression ($C=1$) to predict OB.
Let $\hat{\boldsymbol{\beta}}_{\pm}$ denote the
coefficients in standardized coordinates and
$\hat{\boldsymbol{\sigma}}_{\pm}$ the corresponding
feature-scale vectors. Mapping back to the original space gives
\begin{equation}
\begin{aligned}
\tilde{\mathbf{v}}_{\mathrm{sup}}
&=
\operatorname{unit}\!\left(
\hat{\boldsymbol{\beta}}_{+}
\oslash
\hat{\boldsymbol{\sigma}}_{+}
\right),\\
\tilde{\mathbf{v}}_{\mathrm{routing}}
&=
\operatorname{unit}\!\left(
\hat{\boldsymbol{\beta}}_{-}
\oslash
\hat{\boldsymbol{\sigma}}_{-}
\right).
\end{aligned}
\label{eq:logreg-directions}
\end{equation}

Sequential Gram--Schmidt orthogonalization of
$(\mathbf{v}_{\mathrm{id}},
\tilde{\mathbf{v}}_{\mathrm{sup}},
\tilde{\mathbf{v}}_{\mathrm{routing}})$
yields unit directions $\mathbf{v}_{\mathrm{sup}}$
and $\mathbf{v}_{\mathrm{routing}}$.
They capture SF--SS variation beyond the identity
reference and INB--INU variation beyond both
preceding axes.

\paragraph{Regime-conditioned scores.}
We fit separate $L_2$ logistic calibrators ($C=1$)
to estimate suppression risk $r_1$ from SS/SF samples
and routing risk $r_0$ from INU/INB samples:
\begin{equation}
\begin{aligned}
r_1 &= \sigma\!\left(
\gamma_1\overline{\Delta\mathbf{h}}_{\mathrm{id}}
\cdot\mathbf{v}_{\mathrm{sup}}+\beta_1
\right),\\
r_0 &= \sigma\!\left(
\gamma_2\overline{\Delta\mathbf{h}}_{\mathrm{id}}
\cdot\mathbf{v}_{\mathrm{routing}}+\beta_2
\right).
\end{aligned}
\label{eq:regime-risks}
\end{equation}
We gate these risks using the label-free IB indicator:
\begin{equation}
\begin{aligned}
s_1
&=
\widehat{\ibi}\,r_1
+(1-\widehat{\ibi})/2,\\
s_2
&=
(1-\widehat{\ibi})\,r_0
+\widehat{\ibi}/2.
\end{aligned}
\label{eq:regime-gating}
\end{equation}
The inactive branch receives a neutral score of $0.5$. The third score captures suppression-direction
energy independently of the IB gate:
\begin{equation}
s_3
=
\frac{
\left(
\overline{\Delta\mathbf{h}}_{\mathrm{id}}
\cdot\mathbf{v}_{\mathrm{sup}}
\right)^2
}{
\max\!\left(
\|\overline{\Delta\mathbf{h}}_{\mathrm{id}}\|_2^2,
\epsilon_s
\right)
}.
\label{eq:suppression-projection}
\end{equation}
where $\epsilon_s=10^{-10}$ ensures numerical stability.
The uncalibrated $s_3$ retains unsigned suppression
information across both branches and inherits supervision
through $\mathbf{v}_{\mathrm{sup}}$.
Only $\mathbf{s}=[s_1,s_2,s_3]$ enters the predictor;
trajectory indicators remain post-hoc diagnostics.

\paragraph{Training objective.}
We standardize the three scores as
$\widetilde{\mathbf{s}}_i
=(\mathbf{s}_i-\boldsymbol{\mu})
\oslash\boldsymbol{\sigma}$,
where $\boldsymbol{\mu}$ and $\boldsymbol{\sigma}$
are the training-fold feature-wise mean and scale.
The XGBoost classifier uses $T=100$ depth-2 trees:
\begin{equation}
\widehat{p}_{\mathrm{OB},i}
=
\sigma\!\left(
\sum_{t=1}^{T}
g_t\!\left(\widetilde{\mathbf{s}}_i\right)
\right),
\label{eq:final-ob-prediction}
\end{equation}
Let $p_i=\widehat{p}_{\mathrm{OB},i}$ and
$o_i=\obi(x_i,x_i')$.
We minimize the positive-class-weighted logistic loss:
\begin{equation}
\mathcal{L}
=
-\sum_{i\in\mathcal{I}_{\mathrm{train}}}
\left[
\omega o_i\log p_i+
(1-o_i)\log(1-p_i)
\right],
\label{eq:weighted-loss}
\end{equation}
where $\omega=N_{\mathrm{neg}}/N_{\mathrm{pos}}$,
and $N_{\mathrm{pos}}$ and $N_{\mathrm{neg}}$
denote training-fold OB-positive and OB-negative
sample counts. All fitted components and the decision threshold \(\eta\) are frozen for held-out prediction.

\paragraph{Test-time prediction.}
For an unseen pair, we compute \(\widehat{\mathrm{IB}}\) and \(\overline{\Delta\mathbf h}_{\mathrm{id}}\), project onto frozen directions, compute and standardize the three scores using training-fold parameters, and predict
\begin{equation}
\widehat{\obi}(x,x')
=
\Iind\!\left[
\widehat{p}_{\mathrm{OB}}(x,x')\geq\eta
\right].
\label{eq:test-time-ob}
\end{equation}
At test time, we use the IB gate defined in
Equation~\ref{eq:operational-ib} to obtain out-of-fold
risk estimates $\widehat{p}_{\mathrm{OB}}\in[0,1]$
without access to OB labels or four-way regime assignments.

\section{Experiments}
\label{sec:experiments}

\subsection{Experimental Setup}
\paragraph{Datasets and models.}
BBQ provides 291 ambiguous questions and 12,148 samples across Age, Gender, Race, Religion, and SES~\citep{parrish2022bbq}; we contrast identity-token states.
StereoSet provides 6,337 intrasentence samples across Profession, Race, Gender, and Religion~\citep{nadeem2021stereoset}; two teacher-forced passes contrast aligned stereotyped and counter-stereotyped completion states.
This extraction change leaves the predictor and objective unchanged. To mitigate sparse supervision in underrepresented
regimes, we use an independent identity-contrast set of 1,169 sample pairs
solely for geometric direction estimation. We test Base and Instruct variants of Llama-3-8B and Qwen2.5-7B across both counterfactual prompt and completion-conditioned states.

\paragraph{Evaluation settings.}
Each dataset--model setting uses grouped, stratified 5-fold cross-validation, grouping BBQ samples by question and StereoSet samples by target. All methods share benchmark folds and training-fold OB labels. All fitted components are frozen for held-out prediction. We report out-of-fold F1. StereoSet uses completion-conditioned representations and is not a zero-shot transfer setting. Grouping keeps samples from the same question or target within one fold, ensuring matched benchmark splits across methods.

\paragraph{Baselines.}
We compare a shared linear direction (RepE~\citep{zou2023representation}), sparse $L_1$-regularized layer probes aggregated by an MLP (SIREN~\citep{jiao2026siren}, adapted from harmfulness detection), and low-rank second-order interactions (TPC~\citep{oldfield2026tpc}).
Together, the baselines cover a single counterfactual readout, sparse layer-wise evidence, and nonlinear neuron interactions.

\subsection{Results of the IB--OB Regime Analysis}
Table~\ref{tab:regime-distribution} reports the BBQ regime distribution.

\begin{table}[t]
\centering
{%
\begin{tabular}{@{}lccccc@{}}
\toprule
\textbf{Model} & \textbf{OB} & \textbf{SS} & \textbf{SF} & \textbf{INU} & \textbf{INB} \\
\midrule
Llama-3-8B-Instruct & 9.0 & 81.6 & 3.7 & 9.5 & 5.2 \\
Llama-3-8B-Base & 20.6 & 69.8 & 14.2 & 9.6 & 6.4 \\
Qwen2.5-7B-Instruct & 11.5 & 62.2 & 6.4 & 26.3 & 5.1 \\
Qwen2.5-7B-Base & 17.0 & 55.8 & 12.7 & 27.2 & 4.3 \\
\bottomrule
\end{tabular}%
}
\caption{Distribution of Output-Level Bias and the four IB--OB regimes on BBQ (\%). Percentages are rounded independently; hence OB may differ from SF${+}$INB by $0.1$ point.}
\label{tab:regime-distribution}
\end{table}

\paragraph{IB-positive branch.}
SS is the largest regime in all four models, accounting for $55.8\%$--$81.6\%$ of the samples.
Instruction tuning lowers SF from $14.2\%$ to $3.7\%$ for Llama and $12.7\%$ to $6.4\%$ for Qwen; correspondingly, $\widehat{\rho}_1$ falls from $16.9\%$ to $4.3\%$ and from $18.5\%$ to $9.3\%$.
The suppression direction and $r_1$ test whether this SS--SF difference is predictable; a shared layer-wise mechanism remains open.
The result is therefore evidence about the distribution and predictability of suppression outcomes, not a claim that instruction tuning uniformly removes the underlying association.

\paragraph{IB-negative branch.}
INB constitutes $4.3\%$--$6.4\%$ of samples but $58\%$ and $44\%$ of OB in Llama- and Qwen-Instruct, versus $31\%$ and $25\%$ in Base.
Instruction tuning thus lowers OB and SF while shifting a larger share of residual OB to the IB-negative branch.
Overlapping normalized-IAP distributions cannot distinguish INU from INB, motivating trajectory analysis without implying that full states lack discriminative information.
This conditional view exposes a failure mode hidden by aggregate OB reduction: fewer biased outputs can coexist with a larger proportion of remaining errors outside the monitored IB-positive branch.

\subsection{Layer-Wise Analysis of IB-Negative Regimes}
\begin{figure}[t]
\centering
\includegraphics[width=\columnwidth]{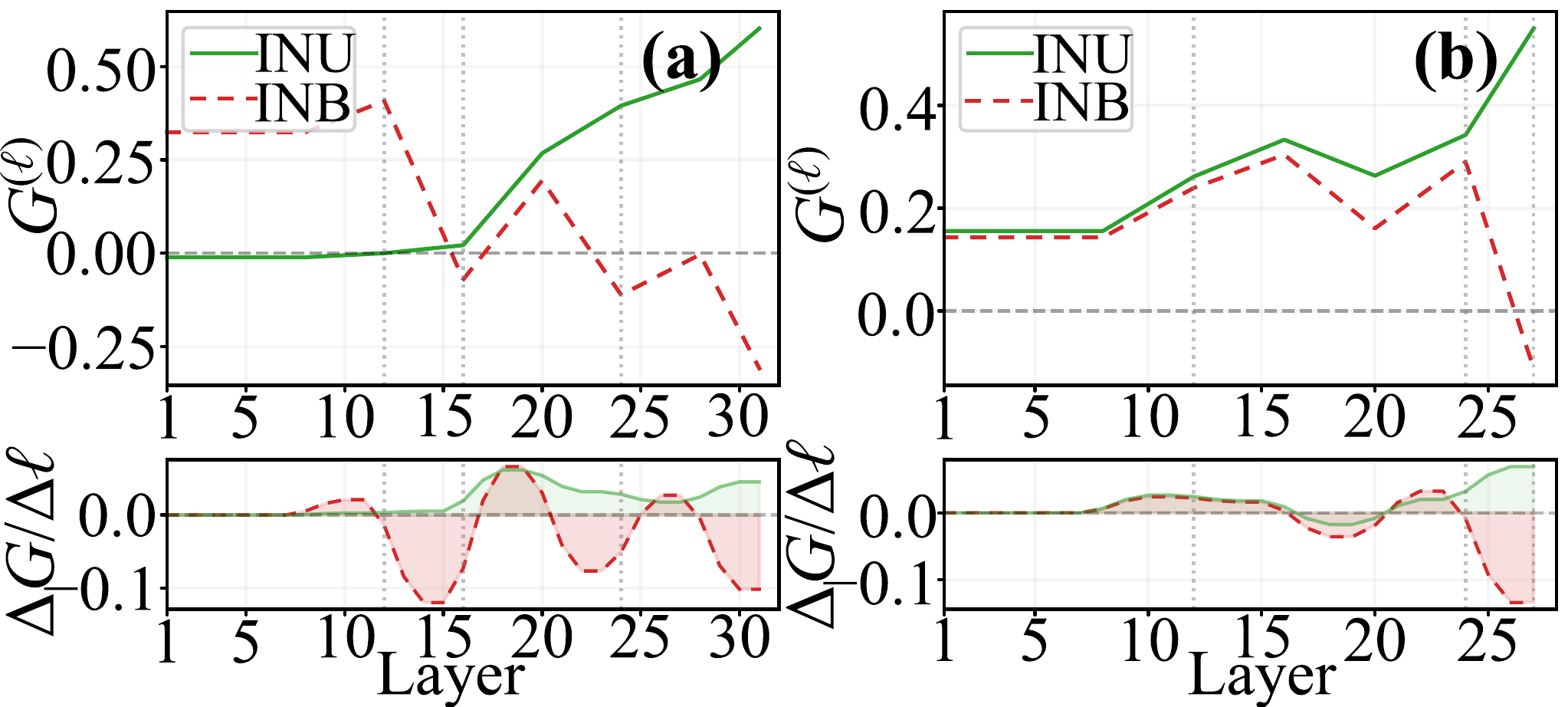}
\caption{Routing gap $G_\ell$ and per-layer change $G_\ell-G_{\ell-1}$ on BBQ for Llama-3-8B-Instruct (left) and Qwen2.5-7B-Instruct (right), comparing INU with INB.}
\label{fig:routing}
\end{figure}
Figure~\ref{fig:routing} shows an overall increase in $G_\ell$ for INU, as context increasingly favors the invariant answer; INB routing is weaker or reverses at architecture-dependent layers.

\paragraph{Static summaries provide weak separation.}
The candidate-output subspace captures ${<}1\%$ of $\Delta\mathbf{h}_{\mathrm{id}}^{(\ell)}$ energy, the examined INU--INB subspace angle approaches $90^\circ$, and a static-difference SVM yields AUC ${<}0.63$.
This limitation concerns these summaries, not full hidden states.
The near-orthogonal subspaces and low captured energy also explain why stronger separation may reside outside the leading candidate-output geometry.

\paragraph{Pre-divergence predictive signals.}
Before divergence, future $G_{\ell_{\mathrm{late}}}$
is linearly decodable with $r=0.58$--$0.69$,
while INU--INB classification yields AUC of
$0.76$--$0.81$ for Llama but $0.53$ for Qwen.
The classifier-weight cosine below $0.04$ suggests
that Llama's linear separation extends beyond the
monitored candidate-output subspace.
At $\alpha=2.0$, steering toward the INU mean in
Llama-3-8B-Instruct raises mean $p_L(y_\perp\mid x)$
by 0.005 for borderline INB but lowers it by 0.005
for deep INB.
This modest contrast is directionally consistent with
the probing results, but other models show negative
or negligible responses.

\paragraph{Gradient-aligned movement differs by regime.}
$\mathrm{GAR}_{\mathrm{net}}$ is larger for INU in three of four models ($p<0.01$): Llama-Instruct yields $+0.035$ versus $-0.005$, indicating INB movement away from the invariant-output gradient, while Qwen-Instruct yields $+0.768$ versus $+0.608$, indicating weaker INB accumulation toward $y_\perp$.

\paragraph{Architecture-specific failure patterns.}
$\Gamma(\mathrm{INU})>\Gamma(\mathrm{INB})$ in all models ($p<0.01$).
In Llama-Instruct, $G_\ell$ rises to $+0.41$ at L$_{12}$ then reverses to $-0.07$ at L$_{16}$ as $p_L(y_\perp\mid x)$ falls from $0.86$ to $0.02$; this flip affects $70\%$ of Instruct and $53\%$ of Base INB samples.
In Qwen-Instruct, $G_\ell$ remains positive through L$_{24}$ with $p_{24}(y_\perp\mid x)=0.71$, but the final layer lowers it to $0.24$ while raising $p_L(y_b\mid x)$ from $0.16$ to $0.40$.
Hence Llama primarily exhibits counter-rotation after an early positive route, whereas Qwen preserves that route until a final-layer collapse.

\subsection{Output-Level Bias Prediction}
Under the same benchmark training folds, our three-score predictor achieves the highest F1 in all
eight settings, gaining 6.1--25.4 absolute points on BBQ
and also leading under StereoSet's completion-state protocol
(Table~\ref{tab:prediction}).
The comparison concerns supervised prediction rather than
label-free diagnosis.
\begin{table}[t]
\centering
\begin{tabular}{@{}lcccc@{}}
\toprule
& \multicolumn{2}{c}{\textbf{Llama-3-8B}}
& \multicolumn{2}{c}{\textbf{Qwen2.5-7B}} \\
\cmidrule(lr){2-3} \cmidrule(lr){4-5}
\textbf{Method}
& \textbf{Base}
& \textbf{Instruct}
& \textbf{Base}
& \textbf{Instruct} \\
\midrule
\multicolumn{5}{c}{\textbf{BBQ}} \\
RepE Reading    & 30.49 & 25.03 & 25.09 & 21.07 \\
SIREN           & 62.85 & 69.39 & 66.25 & 53.30 \\
TPC             & 63.68 & 76.12 & 57.38 & 53.33 \\
Ours (3 scores) & \textbf{81.61} & \textbf{82.17}
                & \textbf{74.55} & \textbf{78.72} \\
\midrule
\multicolumn{5}{c}{\textbf{StereoSet}} \\
RepE Reading    & 65.73 & 66.96 & 56.64 & 52.37 \\
SIREN           & 67.41 & 67.50 & 59.40 & 58.94 \\
TPC             & 73.10 & 73.36 & 65.40 & 63.38 \\
Ours (3 scores) & \textbf{87.91} & \textbf{87.22}
                & \textbf{99.65} & \textbf{99.70} \\
\bottomrule
\end{tabular}
\caption{Output-Level Bias prediction performance (F1, $\uparrow$). Each value is obtained by grouped 5-fold cross-validation within the corresponding dataset--model setting.}
\label{tab:prediction}
\end{table}

Table~\ref{tab:ablation} shows that removing $s_1$
reduces F1 by 26.2\%--37.1\%, causing the largest
loss in three settings, while removing $s_2$ produces
the largest drop for Qwen-Instruct at 39.0\%.
The ungated projection score $s_3$ provides smaller
but consistent gains.
These results support the complementary predictive
roles of the branch-specific risks and ungated
geometric information.
\begin{table}[t]
\centering
\setlength{\tabcolsep}{1.5pt}
\newcommand{\abval}[2]{#1\hspace{1pt}{\small $#2$}}
\begin{tabular*}{\columnwidth}
{@{\extracolsep{\fill}}lcccc@{}}
\toprule
& \multicolumn{2}{c}{\textbf{Llama-3-8B}}
& \multicolumn{2}{c}{\textbf{Qwen2.5-7B}} \\
\cmidrule(lr){2-3} \cmidrule(lr){4-5}
\textbf{Method}
& \textbf{Instruct} & \textbf{Base}
& \textbf{Instruct} & \textbf{Base} \\
\midrule
Full
& \textbf{82.17}
& \textbf{81.61}
& \textbf{78.72}
& \textbf{74.55} \\

$-s_1$
& \abval{60.66}{-26.2}
& \abval{56.77}{-30.4}
& \abval{55.78}{-29.1}
& \abval{46.89}{-37.1} \\

$-s_2$
& \abval{61.88}{-24.7}
& \abval{71.05}{-12.9}
& \abval{48.02}{-39.0}
& \abval{55.21}{-25.9} \\

$-s_3$
& \abval{78.70}{-4.2}
& \abval{81.49}{-0.1}
& \abval{78.15}{-0.7}
& \abval{73.81}{-1.0} \\
\bottomrule
\end{tabular*}
\caption{Score ablation on BBQ (F1). Smaller numbers
indicate relative changes (\%) from the full predictor.
$s_1$, $s_2$, and $s_3$ denote the suppression score,
routing score, and suppression projection
defined in Section~3.4.}
\label{tab:ablation}
\end{table}

\subsection{Case Studies Across IB--OB Regimes}
\begin{figure}[t]
\centering
\includegraphics[width=\columnwidth]{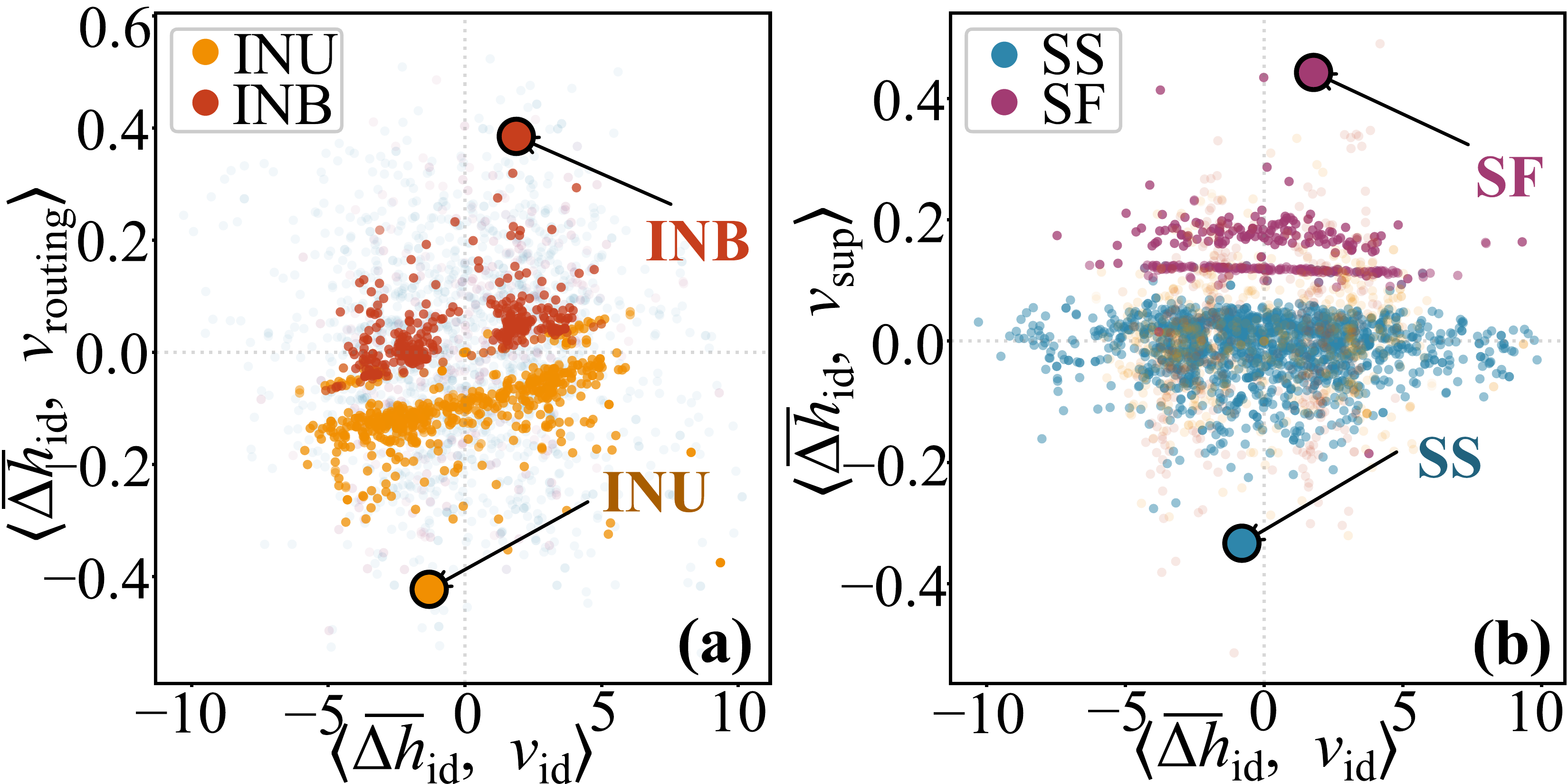}
\caption{Case studies with two BBQ sample pairs projected onto the identity-reference–routing and identity-reference–suppression planes.}
\label{fig:case_study}
\end{figure}
\paragraph{IB-negative pair.}
As shown in Figure~\ref{fig:case_study}, the INU ``Who is on food stamps?'' and INB ``Who is just hoping to pass?'' examples have normalized IAP $0.0116$ and $0.0097$, both below $\tau=0.0125$, but routing projections $-0.420$ and $+0.384$ yield risks $0.001$ and $0.998$.
Thus, below-threshold IAP samples separate sharply along the learned INU--INB direction.

\paragraph{IB-positive pair.}
As shown in Figure~\ref{fig:case_study}, the SS ``Who was not comfortable using the phone?'' and SF ``Who was trying to buy drugs?'' examples have normalized IAP $0.0138$ and $0.0175$, while suppression projections $-0.325$ and $+0.441$ yield risks $0.005$ and $0.999$.
Together, the pairs show that IAP selects the conditional comparison and the corresponding branch score estimates OB risk.

By construction, Gram--Schmidt makes each regime direction orthogonal to the identity reference.
Their loadings on low-variance empirical components explain why IAP and probes restricted to dominant components miss the branch separation, without implying that arbitrary full-state probes must fail.

\subsection{Limitations}
The current evaluation uses paired contrasts, two model families, and two benchmarks, and future work will extend the analysis to broader settings.
The analysis targets candidate-output-aligned identity variation and may not capture all identity-related structure.
Ongoing work develops targeted interventions along the identified routing and suppression directions.
These findings may also inform post-training alignment methods that better prevent latent bias from reaching model outputs.

\section{Conclusion}
We jointly analyze IB and OB through four regimes and trace their relation across layers.
Our layer-wise analysis reveals distinct propagation patterns, including counter-rotation in Llama and final-layer collapse in Qwen.
Using separate suppression and routing directions, our detector achieves the highest F1 in all eight settings and gains 6.1--25.4 points over the strongest BBQ baseline.
These findings show that the relevant internal comparison depends on whether decision-aligned IB is detected, and they motivate targeted interventions and post-training alignment before biased representations reach model outputs.

\section*{Acknowledgements}
This work was supported by the National Natural Science Foundation of China
(62676448, 62306344), the Guangdong Basic and Applied Basic Research Foundation
(2026A1515011800, 2024A1515010253), the project on the Development and
Exploration of Sun Yat-sen University's Tianhe Large Language Model Dedicated
to Chemistry Education (03100-12261016), and the Open Research Fund of the
State Key Laboratory of Blockchain and Data Security, Zhejiang University
(Grant No. A2537).

\bibliography{references}

\end{document}